\documentclass[10pt,letterpaper,twocolumn]{article}
\usepackage[T1]{fontenc}
\usepackage{times}
\usepackage[letterpaper,textwidth=6.875in,textheight=9in,top=0.96in,columnsep=0.3125in,footskip=24pt]{geometry}
\usepackage{amsmath,amssymb,bm}
\usepackage{graphicx}
\usepackage{balance}
\usepackage{booktabs,array,multirow}
\usepackage[font=small,labelfont=bf,labelsep=period,skip=5pt]{caption}
\usepackage{xcolor,microtype,titlesec}
\usepackage[breaklinks,colorlinks,bookmarksnumbered]{hyperref}
\definecolor{linkblue}{HTML}{235889}
\hypersetup{citecolor=linkblue,linkcolor=linkblue,urlcolor=linkblue,
 pdftitle={SceneGrow: Progressive Feed-Forward Reconstruction of Temporally Consistent Driving Scenes},
 pdfauthor={Haiyun Wei, Jianan Fu, Fan Lu, Hong Cai, Anchun Zhang, Xiaomao Li, Guang Chen},
 pdfsubject={Computer Vision and Pattern Recognition},
 pdfkeywords={SceneGrow, dynamic scene reconstruction, global scene fusion, Gaussian splatting}}
\ifdefined\pdfglyphtounicode
  \pdfglyphtounicode{parenleftbig}{0028}
  \pdfglyphtounicode{parenrightbig}{0029}
  \pdfglyphtounicode{parenleftBig}{0028}
  \pdfglyphtounicode{parenrightBig}{0029}
  \pdfglyphtounicode{parenleftbigg}{0028}
  \pdfglyphtounicode{parenrightbigg}{0029}
  \pdfglyphtounicode{bracketleftbig}{005B}
  \pdfglyphtounicode{bracketrightbig}{005D}
  \pdfglyphtounicode{radicalBig}{221A}
  \pdfglyphtounicode{summationtext}{2211}
  \pdfglyphtounicode{summationdisplay}{2211}
  \pdfglyphtounicode{hatwide}{02C6}
  \pdfglyphtounicode{tildewide}{02DC}
\fi
\titleformat{\section}{\raggedright\large\bfseries}{\thesection.}{.4em}{}
\titleformat{\subsection}{\raggedright\fontsize{10.8}{12.6}\selectfont\bfseries}{\thesubsection.}{.4em}{}
\titleformat{\paragraph}[runin]{\normalsize\bfseries}{}{0pt}{}
\titlespacing*{\section}{0pt}{11pt plus 2pt minus 2pt}{5pt}
\titlespacing*{\subsection}{0pt}{9pt plus 1pt minus 2pt}{4pt}
\titlespacing*{\paragraph}{0pt}{10pt plus 1pt minus 1pt}{.55em}
\newcommand{\bval}[1]{\textbf{#1}}
\newcommand{\flag}{\ensuremath{^{\ast}}}
\newcommand{\up}{\ensuremath{\uparrow}}
\newcommand{\dn}{\ensuremath{\downarrow}}
\newcommand{\RefFig}[1]{Figure~\ref{fig:#1}}
\newcommand{\RefTab}[1]{Table~\ref{tab:#1}}
\newcommand{\RefSec}[1]{Sec.~\ref{sec:#1}}
\newcommand{\App}[1]{Appendix~\ref{app:#1}}
\newcommand{\sectiontitle}{SceneGrow: Progressive Feed-Forward Reconstruction\\[3pt]of Temporally Consistent Driving Scenes}
\newcommand{\affmark}[1]{\textsuperscript{#1}}
\newcommand{\paperbyline}{%
  Haiyun Wei\affmark{1,3}\quad Jianan Fu\affmark{2,3}\quad
  Fan Lu\affmark{1}\quad Hong Cai\affmark{3}\quad
  Anchun Zhang\affmark{3}\quad Xiaomao Li\affmark{2}\quad Guang Chen\affmark{1}}
\newcommand{\paperaffiliations}{%
  \affmark{1}\,Tongji University\qquad
  \affmark{2}\,Shanghai University\qquad
  \affmark{3}\,51Sim}
\begin{document}
\twocolumn[{
  \centering
  \vspace*{9pt}
  {\fontsize{16.5}{19}\selectfont\bfseries \sectiontitle\par}
  \vspace{12pt}
  {\fontsize{11.3}{14}\selectfont\paperbyline\par}
  \vspace{4pt}
  {\fontsize{10}{12}\selectfont\paperaffiliations\par}
  \vspace{17.49pt}
}]
\begin{center}
\large\bfseries Abstract
\end{center}
\vspace{-3pt}
\noindent\textit{
Reconstructing long driving sequences requires a scene representation that remains coherent
across temporal clips. Independent feed-forward predictions can disagree across clips, while
scene-specific optimization is costly. We propose \textbf{SceneGrow}, combining progressive
global Gaussian scene growth with multi-stage feed-forward refinement. Clip-level reconstructions
are accumulated into a common static background and canonical dynamic instances, preserving
existing spatial support while admitting newly observed content. A refiner then predicts bounded
geometry and appearance updates from multi-view image features, rendering residuals, depth
relationships, and photometric-gradient cues. Offline-optimized Gaussian attributes provide
parameter-space supervision, complemented by image-space supervision. At inference, all network
weights are frozen, and six feed-forward passes predict scene corrections. Experiments on driving
sequences examine reconstruction fidelity and cross-clip continuity; qualitative Argoverse 2
results assess cross-dataset transfer.}

\section{Introduction}\label{sec:intro}

Reconstructing dynamic driving scenes from long image sequences supports autonomous driving
simulation, novel-view synthesis, and data-driven driving systems. Beyond each observation's
geometry and appearance, long-sequence reconstruction must preserve spatial structure and temporal
consistency as the environment evolves. Achieving such consistency while maintaining high
reconstruction quality and computational efficiency remains a fundamental challenge.

Recent advances in neural scene representations have enabled two major paradigms for driving scene
reconstruction. \textbf{Optimization-based methods}, particularly those built upon Neural Radiance
Fields (NeRF) and 3D Gaussian Splatting (3DGS), achieve high-fidelity reconstruction by fitting
scene-specific representations to multi-view observations. Despite their reconstruction quality,
these approaches typically require substantial per-scene optimization, limiting their scalability
to large collections of driving sequences. In contrast, \textbf{feed-forward methods} learn to
directly predict scene representations from input observations, offering efficient inference and
the ability to generalize across scenes. However, extending such methods from short temporal clips
to long driving sequences remains challenging. Since local reconstructions are typically produced
independently, their geometric and appearance predictions may become inconsistent across
overlapping temporal segments. Simply transforming and aggregating these predictions into a common
coordinate system cannot fully resolve redundant geometry, conflicting observations, or
discrepancies between independently reconstructed dynamic objects. Moreover, although combining
multiple clips can extend the spatial coverage of a scene, errors introduced during local
reconstruction may persist in the resulting global representation. Correcting these errors through
additional per-scene optimization would undermine the efficiency advantages of feed-forward
reconstruction. These limitations highlight two fundamental challenges: \textbf{how to construct a
temporally coherent global scene from independently reconstructed clips, and how to effectively
refine the resulting representation without expensive scene-specific optimization.}

We propose \textbf{SceneGrow}, a progressive feed-forward framework that maintains a persistent
global Gaussian scene. Our central idea is to preserve reconstructed content as observations
accumulate, so that successive clips contribute to one scene spanning the sequence. This motivates
two complementary processes. \textbf{Progressive global scene growth} integrates clip-level
predictions across time, while \textbf{scene-conditioned feed-forward refinement} revisits the
accumulated representation to correct reconstruction errors. Together, they connect the
construction of a persistent scene with the correction of geometry and appearance using multi-view
evidence.

Specifically, SceneGrow first reconstructs local Gaussian representations from posed multi-view
images and depth evidence using a clip-level feed-forward reconstruction network. These local
representations are then progressively integrated into a common global scene, where previously
reconstructed regions are preserved and updated as new observations become available. To maintain
consistency across temporal segments, we represent the static environment in a common world
coordinate system while associating dynamic objects with canonical instance representations,
allowing observations of the same object to be aligned across different clips. Although this
progressive construction provides a unified scene representation, reconstruction errors inherited
from local predictions may still remain. We therefore introduce a \textbf{scene-conditioned
feed-forward refinement} module that leverages both the existing global Gaussians and their
associated visual evidence. By combining multi-view image features, rendering residuals, depth
relationships, and photometric gradient cues through multi-view and local Gaussian neighborhood
attention, the network learns to predict residual corrections to Gaussian geometry and appearance.
Trained offline using optimized scene representations as teachers, the refinement network predicts
scene corrections with frozen weights at inference.

We evaluate SceneGrow on long-sequence driving scene reconstruction, including a cross-dataset
setting in which the model is trained on the Waymo Open Dataset and evaluated on Argoverse 2. The
experiments demonstrate the effectiveness of combining progressive global scene construction with
learned refinement for improving reconstruction quality and temporal consistency.

Our contributions are threefold: (1) a framework unifying clip-level prediction, persistent scene
growth, and learned refinement; (2) visibility- and distance-aware integration of a common static
background and canonical actors; and (3) gradient-conditioned refinement supervised by Gaussian
teachers. Waymo experiments assess reconstruction, refinement depth, and cross-clip continuity;
Argoverse 2 provides qualitative zero-shot transfer.
\section{Related Work}\label{sec:related}

\begin{figure*}[t]
\centering
\includegraphics[width=\linewidth]{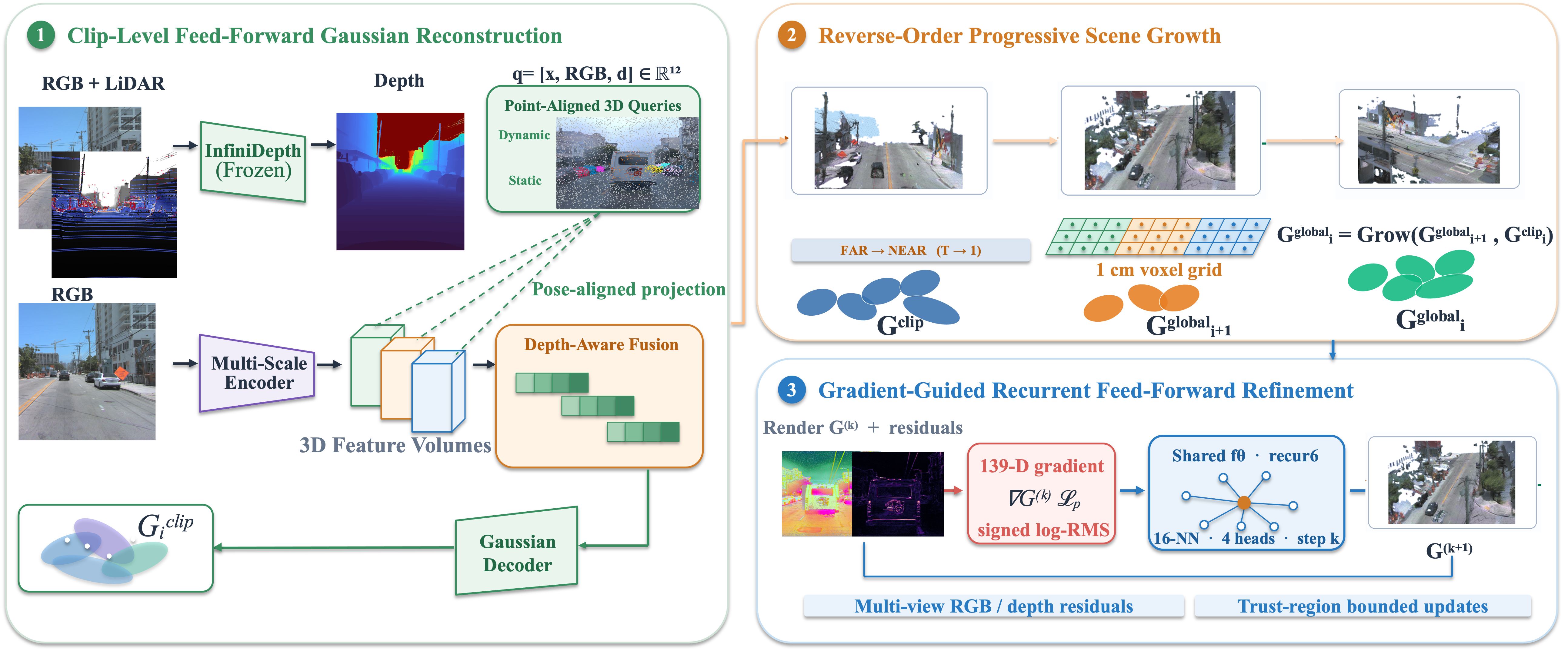}
\caption{\textbf{Overview of SceneGrow.} The framework comprises (1) clip-level feed-forward
Gaussian reconstruction from multi-view RGB and depth, (2) reverse-order progressive integration into
a persistent global scene, and (3) gradient-guided recurrent feed-forward refinement using multi-view
residuals and local Gaussian neighborhoods.}
\label{fig:pipeline}
\end{figure*}

\paragraph{Driving Scene Reconstruction.} Optimization-based methods fit static geometry and actors
to observations. Building on 3D Gaussian Splatting~\cite{r16}, Street Gaussians~\cite{r31}
separates backgrounds and actors, PVG~\cite{r4} uses time-dependent Gaussian properties,
Deformable-3DGS~\cite{r34} learns canonical-space deformations, and OmniRe~\cite{r8} organizes
actors with scene graphs. Other work studies self-supervised decomposition~\cite{r13,r20,r32},
global scene graphs with local deformations~\cite{r11}, and learnable actor
trajectories~\cite{r19}. These methods require scene-specific fitting.

Feed-forward methods learn scene prediction across scenes. pixelSplat~\cite{r2} and
MVSplat~\cite{r6} reconstruct sparse views; GS-LRM~\cite{r36} uses transformer-based Gaussian
prediction, and DepthSplat~\cite{r28} combines multi-view depth with monocular priors.
NoPoSplat~\cite{r35} predicts canonical-space Gaussians from unposed images.
DrivingForward~\cite{r23} and Omni-Scene~\cite{r26} address sparse surround-view and ego-centric
inputs. For dynamic scenes, STORM~\cite{r33} aggregates with scene flow, DGGT~\cite{r3} uses
unposed images, and 4DGT~\cite{r30} uses monocular video. AnySplat~\cite{r14} explores
unconstrained pose-free inputs. PointForward~\cite{r9} uses world-space queries and bounding-box
scene graphs; Instant NuRec~\cite{r12} targets driving simulation. SceneGrow builds on
point-aligned reconstruction and integrates local predictions across clips.

\paragraph{Long-Sequence and Incremental Reconstruction.} Long trajectories require retaining
geometry as new and revisited observations arrive. SUDS~\cite{r24} decomposes large urban radiance
fields; DrivingGaussian~\cite{r37} progressively reconstructs backgrounds and dynamic objects.
Hierarchical 3D Gaussians~\cite{r17} and StreetSurfGS~\cite{r10} use hierarchical or segmented
representations. LongSplat~\cite{r18} couples incremental Gaussian reconstruction with pose
estimation. Horizon-GS~\cite{r15} handles aerial-to-ground coverage, while Long-LRM~\cite{r38}
expands feed-forward input coverage. Coverage alone does not ensure dynamic cross-clip consistency.

Persistent updates and learned refinement complement each other. UFO~\cite{r22} recurrently updates
4D scenes using visibility selection and object poses. SplatFormer~\cite{r7} refines Gaussians for
out-of-distribution views, while G3R~\cite{r5} predicts gradient-guided updates.
Fuse-and-Refine~\cite{r25} merges primitives in a hybrid splat--voxel representation, and
ReSplat~\cite{r29} recurrently updates Gaussians from rendering errors without explicit gradient
inputs. SceneGrow combines persistent driving-scene construction with gradient-conditioned
refinement.
\section{Method}\label{sec:method}

\paragraph{Problem Formulation.} We consider a long driving sequence divided into $T$ temporally
ordered multi-camera clips. Clip $i$ contains observations $\mathcal O_i=(I_i,P_i,\Pi_i,\mathcal
B_i)$: multi-view RGB images $I_i$, sparse LiDAR measurements $P_i$, camera parameters and poses
$\Pi_i$, and tracked 3D boxes $\mathcal B_i$. We reconstruct a persistent dynamic Gaussian scene
$G(t)$ with cross-clip consistent geometry and appearance, supporting rendering at novel viewpoints
and times. At inference, network weights remain frozen across scenes, while Gaussian attributes are
predicted from the input observations.

\paragraph{Overview.} \textbf{SceneGrow} decomposes the problem into three successive stages.
First, a clip-level feed-forward backbone predicts local Gaussian reconstructions
$G_i^{\mathrm{clip}}$ from image and depth evidence (\RefSec{clip}). Second, a progressive scene
growth operator incorporates these reconstructions into a persistent global representation,
preserving previously reconstructed static regions and associating dynamic instances across clips
(\RefSec{growth}). Third, a scene-conditioned refiner uses multi-view rendering feedback to predict
residual updates to the global Gaussians (\RefSec{refiner}). To enable the refiner to learn from
high-quality scene-specific solutions, we combine direct Gaussian-space supervision from
offline-optimized scenes with ground-truth image reconstruction during training
(\RefSec{training}). All network weights are frozen at inference; the refiner predicts Gaussian
updates from the input scene and observations.

\subsection{Clip-Level Feed-Forward Gaussian Reconstruction}\label{sec:clip}

Building on PointForward~\cite{r9}, we adapt its point-aligned backbone to predict clip-level
Gaussians $G_i^{\mathrm{clip}}$ from multi-view images and depth evidence. Frozen InfiniDepth
priors support query initialization and depth-aware multi-view feature aggregation. Each Gaussian
stores a center, log-scale, quaternion, opacity logit, and 128-D appearance feature (139 dimensions
total), rendered by a feature rasterizer and decoder $R_\phi$ following neural point
rendering~\cite{r1}. Static Gaussians are stored in world coordinates, while each tracked actor $m$
maintains a canonical set $\mathcal D_m$, associated across clips by track identity and transformed
into world coordinates by its pose $T_{m,t}$ at rendering time; orientations follow the same pose
and temporal lifespans control visibility. We also record each Gaussian's best source-view distance
$d_j^{\mathrm{best}}$ for scene growth.

\subsection{Progressive Global Gaussian Scene Growth}\label{sec:growth}

Independent clip predictions may duplicate surfaces and disagree on Gaussian attributes in
overlaps. Concatenation extends coverage but does not ensure coherence. To address this, SceneGrow
constructs a persistent static field in which new content is admitted only when it is not
sufficiently represented by historical observations, while existing content can incorporate more
reliable evidence.

\paragraph{Reverse-Order Accumulation.} During forward ego-motion, structures first seen at long
range may be revisited from closer views. We therefore process clips in reverse, initializing the
global map with later observations before considering earlier, typically more distant evidence.
Starting from $G_T^{\mathrm{global}}=G_T^{\mathrm{clip}}$, we recursively accumulate
\begin{equation}\label{eq:grow}
G_i^{\mathrm{global}} =
 \operatorname{Grow}\bigl(G_{i+1}^{\mathrm{global}},G_i^{\mathrm{clip}}\bigr),
 \quad i=T-1,\ldots,1.
\end{equation}
The resulting persistent global representation is denoted by $G^{(0)}\equiv
G_{T:1}^{\mathrm{global}}$. Reverse ordering prioritizes observations but does not assume the last
clip is closest to every surface; distance-aware updates below further assess reliability.

\paragraph{Historical Visibility and Gaussian Admission.} At growth step $i$, newly predicted
static Gaussians are compared against the accumulated scene on a global 1~cm voxel grid. Voxel
occupancy removes duplicate primitives, while a historical-visibility test rejects candidates
located in already observed regions. Let $\mathcal H_i$ be the set of valid previously accumulated
camera views used for visibility checking. Following the implementation protocol, immediately
overlapping windows are excluded from this test to avoid suppressing valid newly revealed surfaces.
For a candidate Gaussian center $\mathbf x$, define
\begin{equation}\label{eq:admit}
h_i(\mathbf x)=\mathbb I\bigl[\exists v\in\mathcal H_i:\,
 0<z_v(\mathbf x)\leq D_v\bigl(\pi_v(\mathbf x)\bigr)+\tau\bigr],
\end{equation}
where the indicator is evaluated only for valid in-image projections and $\tau$ is a depth
tolerance. Candidates satisfying $h_i(\mathbf x)=1$ are treated as historically observed and are
not added as new primitives. Candidates outside historical coverage may be admitted if the
corresponding voxel is unoccupied. The procedure distinguishes \emph{retaining} reconstructed
regions, \emph{fusing} overlapping observations, and \emph{admitting} newly observed geometry.

\paragraph{Distance-Gated Attribute Updates.} We distinguish the decision to insert a Gaussian from
the decision to refresh an existing one. For an admitted static Gaussian $j$, we retain its center
during scene growth to prevent geometric drift, but allow its non-positional attributes $\mathbf
a_j=(\ell_j,\mathbf q_j,\eta_j,\mathbf f_j)$ to be updated. Let $d_{j,i}$ denote the current
source-view distance and $v_{j,i}=\mathbb I[\delta_{j,i}\leq\tau]$ its geometric consistency
indicator, where $\delta_{j,i}$ is the absolute difference between projected Gaussian depth and the
depth prior at the corresponding image location. We define
\begin{equation}\label{eq:distance}
\begin{aligned}
 \alpha_{j,i} &= v_{j,i}\,\mathbb I[d_{j,i}<d_j^{\mathrm{best}}]\,w(d_{j,i}),\\
 w(d)&=\alpha_{\max}u(d)^2\bigl(3-2u(d)\bigr),\\
 u(d)&=\operatorname{clip}\!\left(\frac{d_{\mathrm{far}}-d}{d_{\mathrm{far}}-d_{\mathrm{near}}},0,1\right).
\end{aligned}
\end{equation}
The gate prioritizes depth-consistent observations that are closer than the best previously
recorded source. Attributes are updated by
\begin{equation}\label{eq:attributes}
\begin{aligned}
 \bm{\mu}_{j,i}&=\bm{\mu}_{j,i+1},\\
 \mathbf a_{j,i}&=\mathcal B_{\alpha_{j,i}}\bigl(\mathbf a_{j,i+1},\widehat{\mathbf a}_{j,i}\bigr),
\end{aligned}
\end{equation}
where $\mathcal B_\alpha$ denotes attribute-wise interpolation, including sign-consistent handling
of quaternions. When a closer valid observation is accepted, $d_j^{\mathrm{best}}$ is updated
accordingly. In this way, scene growth preserves previously established spatial support while
incorporating additional image evidence into the persistent representation.

\begin{figure*}[t]
\centering
\includegraphics[width=.69\linewidth]{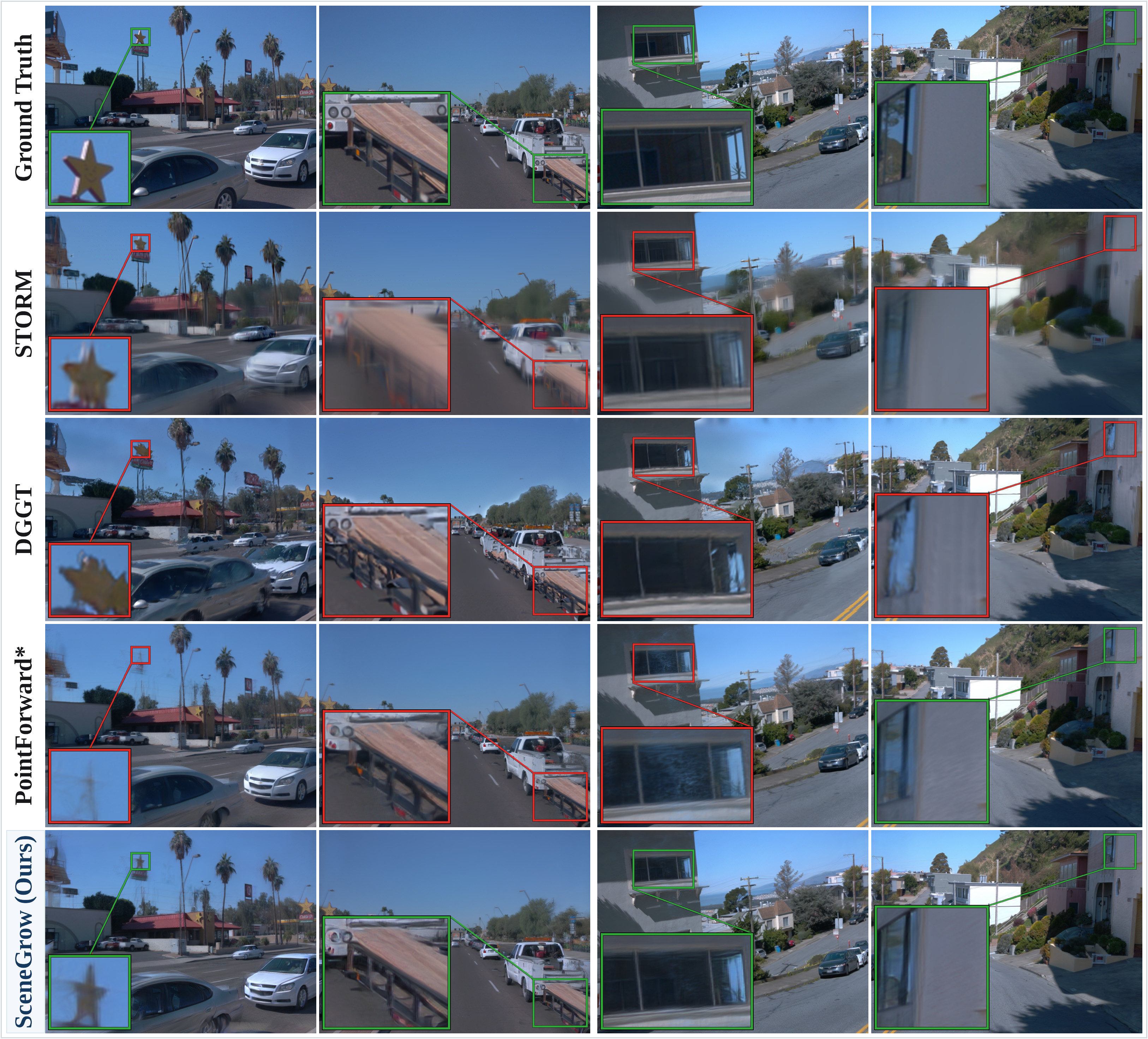}
\caption{\textbf{Waymo qualitative comparison} on scenes B and E. Each pair shows front-left and
front views; boxes mark enlarged details. Matched crops highlight the star-shaped sign, house
window, and vehicle-side and image-edge reconstruction artifacts.}
\label{fig:waymo}
\end{figure*}

\subsection{Scene-Conditioned Feed-Forward Refinement}\label{sec:refiner}

Scene growth establishes a persistent scene, but residual geometric and photometric errors remain.
Starting from $G^{(0)}$, the refinement operator $f_\theta$ successively predicts
$G^{(1)},\ldots,G^{(K)}$ from current scene attributes and context-view feedback, preserving
Gaussian identities and count. Our final model uses $K = 6$ feed-forward passes with the refinement
weights $\theta$ and decoder weights $\phi$ frozen throughout inference.

\paragraph{Gradient-Conditioned Multi-View Evidence.} At pass $k$, we render $G^{(k)}$ into context
cameras and evaluate the mean absolute RGB error $\mathcal L_p$. Differentiating through the
rasterizer gives each Gaussian a 139-D gradient over center, log-scale, quaternion, opacity logit,
and 128-D appearance. Following gradient-conditioned reconstruction~\cite{r5}, we normalize each
attribute group $a$:
\begin{equation}\label{eq:rms}
\begin{aligned}
 r_a &= \max\!\left(\sqrt{\operatorname{mean}_{j,c\in a}(g_{j,c}^2)},10^{-12}\right),\\
 \widetilde g_{j,c}&=\operatorname{sign}(g_{j,c})\log(1+|g_{j,c}|/r_a).
\end{aligned}
\end{equation}
The RMS is computed across the selected Gaussians and channels within each group. Each Gaussian
gathers image features, RGB residuals, and relative differences between its projected depth and
rendered scene depth through visibility-aware cross-view attention. We add the projected gradient
and a learnable step embedding to the fused attribute token, allowing the operator to condition its
correction on the current pass. Four-head graph attention then aggregates approximately 16 nearest
neighbors obtained from Morton-sorted candidate windows, using world coordinates for static
geometry and instance-separated canonical coordinates for actors.

\paragraph{Bounded Residual Updates.} The weight-tied operator predicts a normalized residual
$\mathbf r_{\theta,j}^{(k)}$ with 138 channels: 3 for position, 3 for log-scale, 3 for rotation, 1
for opacity logit, and 128 for appearance. Updates are
\begin{equation}\label{eq:bounds}
\begin{aligned}
 \overline{\Delta}^{(k)}_j&=\mathbf b_j\odot\tanh(\mathbf r^{(k)}_{\theta,j}),\\
 g_j^{(k+1)}&=\mathcal U\bigl(g^{(k)}_j,\overline{\Delta}^{(k)}_j\bigr).
\end{aligned}
\end{equation}
Here $\mathcal U$ adds corrections to center, log-scale, opacity logit, and appearance. For
rotation, it left-multiplies the normalized current quaternion by
$\operatorname{normalize}([1,\overline{\Delta}_q/2])$. Static and dynamic update scales $\mathbf
b_j$ are listed in \App{bounds}. Each pass recomputes rendering evidence and photometric gradients
from its current input. The same parameters are used at step indices 0--5, and $G^{(6)}$ is the
final scene. Photometric derivatives are computed with respect to Gaussian attributes and supplied
as network inputs. The frozen network $f_\theta$ predicts the attribute corrections; computing
these derivatives does not update network weights or apply an optimizer step to the scene.

\subsection{Training Objective and Gaussian Teacher Supervision}\label{sec:training}

\paragraph{Complementary Image and Scene Supervision.} We train \texttt{recur6} to correct image
reconstruction errors while maintaining explicit geometric and appearance targets. During offline
training, scene optimization provides teacher Gaussians $G^\star$ in fixed row-wise correspondence
with the initial scene. With the clip-level backbone frozen, the update operator and image decoder
are trained using
\begin{equation}\label{eq:training}
\mathcal L=\lambda_r\mathcal L_{\mathrm{render}}+\lambda_g\mathcal L_{\mathrm{gauss}},
\end{equation}
where $\mathcal L_{\mathrm{render}}=\|\widehat I-I_{\mathrm{gt}}\|_1+0.2\mathcal
L_{\mathrm{LPIPS}}(\widehat I,I_{\mathrm{gt}})$ supervises held-out non-context images. The main
model uses $(\lambda_r,\lambda_g)=(1,0.05)$. Rendering supervision constrains observable
appearance, while the Gaussian term anchors the predicted scene parameters.

\paragraph{Gaussian-Level Teacher Anchor.} For the five attribute groups $\mathcal
A=\{\mu,\ell,q,\eta,f\}$, we use
\begin{equation}\label{eq:gauss}
\mathcal L_{\mathrm{gauss}} =
 \frac{\sum_j w_j\sum_{a\in\mathcal A}d_a(g_{j,a},g^\star_{j,a})}{\sum_j w_j}.
\end{equation}
Each distance is normalized by the corresponding static or dynamic update scale. Centers use
Smooth-$\ell_1$ on normalized Euclidean distance after posing student and teacher Gaussians into
world coordinates with their respective tracked poses. Rotations use quaternion angular distance;
log-scales, opacity logits, and PCA-projected appearance use absolute differences, averaged over
channels where applicable. The appearance projection is $(\mathbf f_j-\mathbf m)\mathbf B$, with
teacher PCA mean $\mathbf m$ and basis $\mathbf B$. Context-visible Gaussians receive $w_j=1$, and
others $w_j=0.05$.

\paragraph{On-Policy Recurrent Training.} We initialize from a single-step gradient-conditioned
checkpoint and train the operator on intermediate states generated by its current weights. Earlier
passes retain the photometric derivative computation needed as network input, while the outer
training graph across those passes is truncated; the next prediction receives the combined
supervision. This exposes the operator to states along its own refinement trajectory while limiting
training memory. After offline training, all network weights are frozen for the six feed-forward
passes on each test scene. Training details and the supervision ablations are given in \App{design}
and \RefSec{ablation}, respectively.
\section{Experiments}\label{sec:exp}

We evaluate reconstruction across sequence lengths, cross-clip continuity, and the effects of
refinement depth and training design.

\paragraph{Implementation Details.} We denote the single-pass variant as SceneGrow ($K = 1$,
\texttt{recur1}) and the selected six-pass recurrent model as SceneGrow ($K = 6$, \texttt{recur6});
the residual-only ablation is SceneGrow ($K = 1$, w/o gradients). Unless specified otherwise,
SceneGrow refers to the selected six-pass model. We build SceneGrow on a frozen PointForward
backbone with InfiniDepth and sparse LiDAR depth prompting. Images are processed at $576\times768$,
and global scene growth uses a 1~cm voxel grid. The refinement operator and image decoder contain
2.43~M parameters learned during offline training. We train them using AdamW with learning rates of
$10^{-4}$ and $3\times10^{-5}$, respectively, and combine rendering supervision with Gaussian
teacher supervision using $\lambda_g=0.05$. Training uses truncated unrolling with $K_t=4$;
inference applies six feed-forward refinement passes with all network weights frozen across test
scenes. The scene-growth rules and update bounds are described in \RefSec{growth} and \App{bounds},
respectively.

\paragraph{Datasets and Evaluation Protocol.} We evaluate on the Waymo Open Dataset~\cite{r21} and
test zero-shot transfer to Argoverse 2~\cite{r27}. We use the official Waymo split: 798 training
and 202 validation sequences. Sequences contain approximately 20~s of synchronized observations at
10~Hz. Inputs include front, front-left, and front-right cameras, calibration, sparse LiDAR, and
tracked actor boxes. Every fifth timestamp provides context; remaining images are held out. We
evaluate 2, 8, and 16~s sequence lengths. Short-clip evaluation uses nine non-overlapping windows
per sequence. Baseline-specific settings are summarized below and detailed in the supplementary
material. The Waymo-trained model is applied to Argoverse 2 without retraining.

\paragraph{Metrics.} We measure image fidelity with PSNR/SSIM, geometry with depth RMSE on valid
projected LiDAR returns, and novel-view perceptual quality with FID. Cross-clip continuity is
evaluated through boundary discontinuity and space-time appearance profiles. The FID and temporal
analyses use a validation example; their evaluation settings are given in the corresponding
captions.

\begin{table*}[t]
\centering
\caption{\textbf{Waymo reconstruction at 2, 8, and 16~s.} PSNR (dB), SSIM, and depth RMSE (m);
bold marks column-wise best values. \flag Unofficial reproductions or checkpoints.
Evaluation protocols differ; see \App{protocols}.}\label{tab:waymo}
\footnotesize
\setlength{\tabcolsep}{2pt}
\renewcommand{\arraystretch}{1.045}
\begin{tabular*}{\linewidth}{@{\extracolsep{\fill}}l*{9}{c}@{}}
\toprule
& \multicolumn{3}{c}{2~s} & \multicolumn{3}{c}{8~s} & \multicolumn{3}{c}{16~s} \\
\cmidrule(lr){2-4}\cmidrule(lr){5-7}\cmidrule(lr){8-10}
Method & PSNR\up & SSIM\up & D-RMSE\dn & PSNR\up & SSIM\up & D-RMSE\dn & PSNR\up & SSIM\up & D-RMSE\dn \\
\midrule
PointForward\flag~\cite{r9} & 25.33 & 0.779 & 4.23 & 23.96 & 0.744 & 4.38 & 22.98 & 0.719 & 5.87 \\
UFO\flag~\cite{r22} & 23.21 & 0.715 & 6.62 & 20.55 & 0.659 & 6.62 & 19.80 & 0.630 & 7.02 \\
DGGT~\cite{r3} & 22.57 & 0.635 & 6.62 & 21.98 & 0.645 & 7.08 & 19.99 & 0.553 & 8.35 \\
AnySplat~\cite{r14} & 11.01 & 0.432 & 11.05 & 13.99 & 0.477 & 8.32 & 15.14 & 0.486 & 9.31 \\
4DGT~\cite{r30} & 21.35 & 0.595 & 13.92 & 19.51 & 0.587 & 15.85 & 18.24 & 0.553 & 15.19 \\
Instant NuRec~\cite{r12} & 16.88 & 0.512 & 20.94 & 15.41 & 0.528 & 21.44 & 15.92 & 0.535 & 20.89 \\
Street Gaussians~\cite{r31} & 19.38 & 0.756 & 12.18 & 22.41 & \bval{0.787} & 12.40 & 19.74 & 0.661 & 13.11 \\
STORM\flag~\cite{r33} & 23.57 & 0.665 & 4.23 & 17.08 & 0.508 & 13.53 & 15.01 & 0.474 & 17.80 \\
Deformable-3DGS~\cite{r34} & 25.29 & 0.761 & 14.79 & 19.60 & 0.611 & 20.14 & 20.32 & 0.669 & 23.84 \\
\midrule
SceneGrow & \bval{26.80} & \bval{0.801} & \bval{4.11} & \bval{25.49} & 0.760 & \bval{4.06} & \bval{24.77} & \bval{0.741} & \bval{5.36} \\
\bottomrule
\end{tabular*}
\end{table*}
\begin{figure*}[t]
\centering
\includegraphics[width=\linewidth]{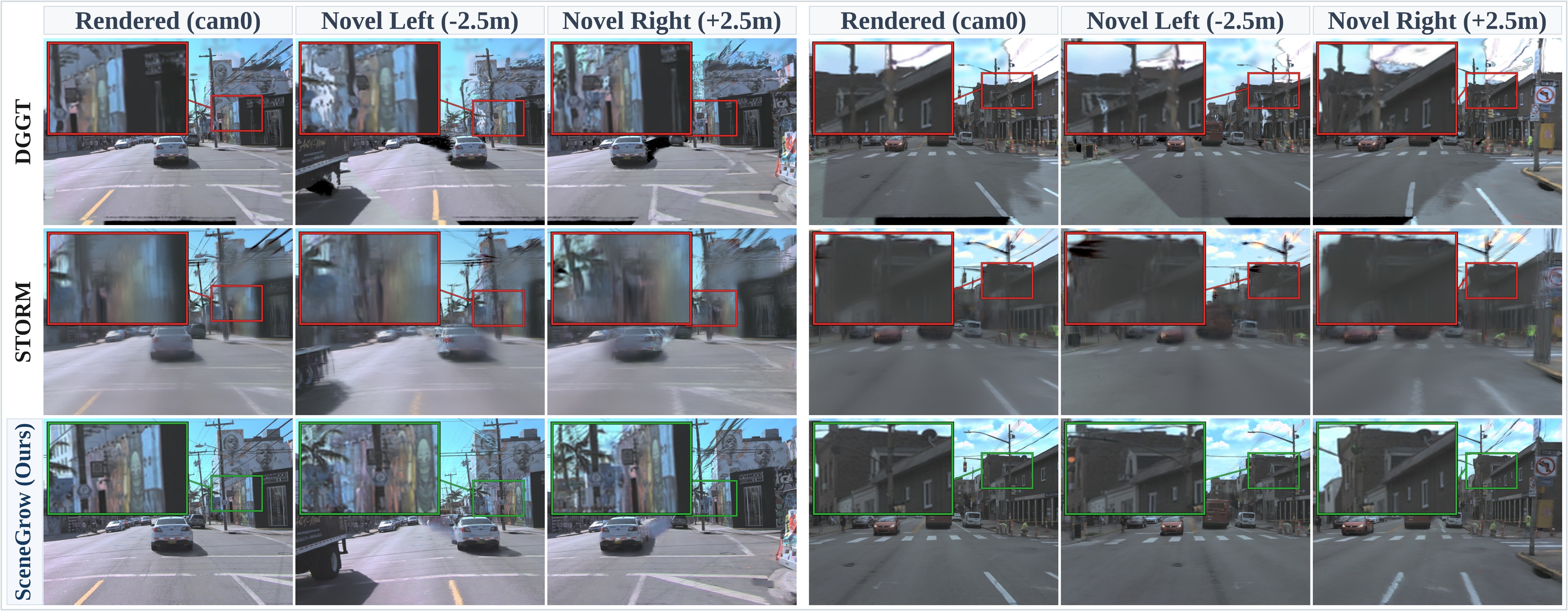}
\caption{\textbf{Zero-shot transfer to Argoverse 2.} Each scene shows the front view and lateral shifts
of $-2.5$ and $+2.5$~m. Boxes mark enlarged details.}
\label{fig:transfer}
\end{figure*}
\begin{table}[t]
\centering
\caption{\textbf{Novel-view FID} on Waymo scene A. \flag Unofficial reproductions or checkpoints.}\label{tab:fid}
\footnotesize
\setlength{\tabcolsep}{3pt}
\renewcommand{\arraystretch}{1.055}
\begin{tabular*}{\linewidth}{@{\extracolsep{\fill}}lrr@{}}
\toprule
Method & 2~s FID\dn & 16~s FID\dn \\
\midrule
PointForward\flag~\cite{r9} & 24.92 & 75.39 \\
UFO\flag~\cite{r22} & 127.33 & 120.02 \\
DGGT~\cite{r3} & 277.39 & 207.11 \\
AnySplat~\cite{r14} & 166.95 & 163.45 \\
4DGT~\cite{r30} & 197.22 & 187.53 \\
Instant NuRec~\cite{r12} & 391.61 & 315.47 \\
Street Gaussians~\cite{r31} & 159.44 & 262.44 \\
STORM\flag~\cite{r33} & 58.69 & 311.19 \\
PVG~\cite{r4} & 64.26 & 95.46 \\
\midrule
SceneGrow & \bval{21.28} & \bval{48.46} \\
\bottomrule
\end{tabular*}
\end{table}
\begin{table}[t]
\centering
\caption{\textbf{Cross-clip continuity} on Waymo scene A across seven seams.
Upper/lower groups use $576\times768$/$160\times240$ images; bold marks group-wise best values.
\flag Unofficial reproduction.}\label{tab:boundary}
\footnotesize
\setlength{\tabcolsep}{2pt}
\renewcommand{\arraystretch}{1.125}
\begin{tabular*}{\linewidth}{@{\extracolsep{\fill}}lrr@{}}
\toprule
Method & $\rho$ & \shortstack{$\Delta$PSNR\up\\(dB)} \\
\midrule
PointForward\flag~\cite{r9} & \bval{3.39} & $\bm{-0.71}$ \\
SceneGrow ($K=1$) & 4.93 & $-0.81$ \\
\midrule
PointForward\flag~\cite{r9} & 9.13 & $-0.78$ \\
SceneGrow ($K=1$) & 13.65 & $-0.99$ \\
DGGT~\cite{r3} & 8.64 & $-0.04$ \\
SceneGrow & \bval{1.02} & $\bm{+0.10}$ \\
\bottomrule
\end{tabular*}
\end{table}

\subsection{Visual Quality}\label{sec:quality}

\paragraph{Baselines.} Tables~\ref{tab:waymo} and~\ref{tab:fid} compare feed-forward methods with
per-scene optimization methods; PVG~\cite{r4} is evaluated only for FID. PointForward and UFO are
unofficial reproductions, STORM uses an unofficial checkpoint, and Deformable-3DGS results are
transcribed. Our UFO reproduction omits the pose inputs used in the original formulation.
Differences in inputs, resolutions, and optimization budgets limit direct comparison; baseline
protocols are detailed in \App{protocols}.

\paragraph{Reconstruction across Sequence Lengths.} \RefTab{waymo} reports PSNR, SSIM, and LiDAR
depth RMSE at 2, 8, and 16 seconds; \RefFig{waymo} shows two Waymo scenes. SceneGrow ($K = 6$)
exceeds our unofficial PointForward reproduction on all metrics at each horizon, while several
feed-forward baselines degrade more over time. Baseline inputs and resolutions differ and are
documented in \App{protocols}.

\paragraph{Novel-View Synthesis.} \RefTab{fid} compares novel-view FID on Waymo scene A after
LANCZOS resampling to $240\times160$. SceneGrow achieves the lowest FID at both 2 and 16~s, with
scores of 21.28 and 48.46, respectively.

\paragraph{Cross-Dataset Transfer.} We apply the Waymo-trained model to Argoverse 2 without
retraining and render front and laterally shifted views (\RefFig{transfer}). SceneGrow retains
recognizable actors and street structure; this is qualitative, not metric evidence.

\subsection{Temporal Consistency}\label{sec:temporal}

\paragraph{Cross-Clip Transitions.} \RefTab{boundary} evaluates seven clip boundaries in a
160-frame sequence. The ratio $\rho=\Delta_{\mathrm{bnd}}/\Delta_{\mathrm{int}}$ divides mean
ground-truth-compensated changes at boundaries by those within clips; values near one indicate no
excess boundary variation. Band $\Delta\mathrm{PSNR}$ is mean PSNR within $\pm 2$ frames of
boundaries minus mean PSNR in clip interiors; negative values indicate a boundary quality drop. At
$160\times240$, SceneGrow obtains $\rho=1.02$ and $\Delta\mathrm{PSNR}=+0.10$ dB, supporting both
smooth transitions and no average quality drop near boundaries in this scene. PointForward obtains
9.13 and $-0.78$ dB, respectively. This comparison changes both global growth and refinement depth,
so it does not isolate either component. Protocol details appear in \App{additional}.

\begin{figure}[t]
\centering
\includegraphics[width=\linewidth]{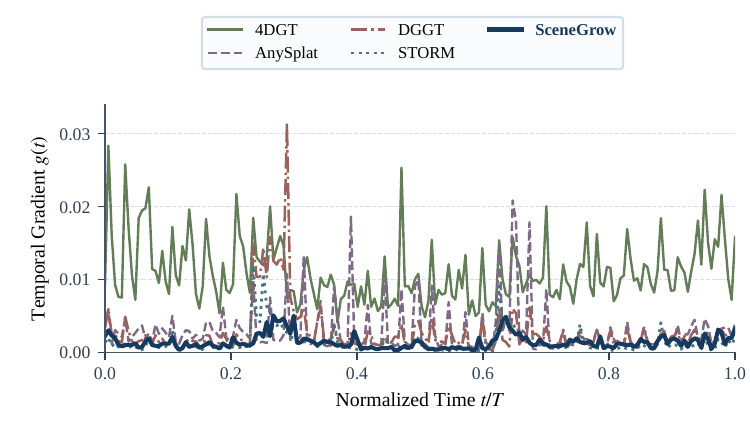}
\caption{\textbf{Adjacent-time RGB change on a novel view.} The horizontal axis is normalized
time $t/T$; $g(t)$ is the mean absolute RGB difference between neighboring frames, averaged over
the fixed strip positions and color channels. Lower values indicate smaller frame-to-frame changes,
and sharp peaks mark abrupt changes.}
\label{fig:temporal}
\end{figure}

\paragraph{Spatiotemporal Consistency Analysis.} We concatenate vertical RGB strips from successive
frames into space-time slices (\RefFig{strips}) and measure their mean adjacent-time RGB change
$g(t)$ (\RefFig{temporal}). On Waymo scene A, SceneGrow shows smoother trajectories and has the
lowest P95 and maximum change, while STORM has a slightly lower mean (\RefTab{gradstats}). Motion,
occlusion, and viewpoint changes also affect these measurements, so they provide qualitative
evidence of consistency.

\begin{table}[t]
\centering
\caption{\textbf{Core-component configurations.} Evaluation protocols differ across growth settings.
The full-model row matches \RefTab{waymo} at 16~s.}\label{tab:core}
\footnotesize
\setlength{\tabcolsep}{4pt}
\renewcommand{\arraystretch}{1.1}
\begin{tabular*}{\linewidth}{@{\extracolsep{\fill}}cccc@{}}
\toprule
\shortstack{Global\\growth} & \shortstack{Multi-stage\\refinement} & \shortstack{PSNR\up\\(dB)} & SSIM\up \\
\midrule
No & No & 25.34 & 0.782 \\
No & Yes & 26.06 & 0.790 \\
Yes & No & 23.55 & 0.702 \\
Yes & Yes & 24.77 & 0.741 \\
\bottomrule
\end{tabular*}
\end{table}
\begin{table}[t]
\centering
\caption{\textbf{Refinement-depth ablation.} Mean PSNR over three Waymo test scenes.}\label{tab:depth}
\footnotesize
\setlength{\tabcolsep}{5pt}
\renewcommand{\arraystretch}{1.1}
\begin{tabular*}{\linewidth}{@{\extracolsep{\fill}}lccc@{}}
\toprule
$K$ & 2 & 4 & 6 \\
\midrule
PSNR (dB)\up & 26.33 & 26.64 & \bval{26.81} \\
\bottomrule
\end{tabular*}
\end{table}
\begin{table}[t]
\centering
\caption{\textbf{Supervision ablation} at $K=1$. Mean PSNR over three Waymo test scenes.}\label{tab:training}
\footnotesize
\setlength{\tabcolsep}{5pt}
\renewcommand{\arraystretch}{1.1}
\begin{tabular*}{\linewidth}{@{\extracolsep{\fill}}lr@{}}
\toprule
Supervision & PSNR (dB)\up \\
\midrule
Gaussian + rendering & \bval{25.85} \\
Rendering only & 24.75 \\
Gaussian only & 25.77 \\
\bottomrule
\end{tabular*}
\end{table}
\begin{table}[t]
\centering
\caption{\textbf{Clip processing order.} Global scene growth without multi-stage feed-forward refinement.}\label{tab:order}
\footnotesize
\setlength{\tabcolsep}{5pt}
\renewcommand{\arraystretch}{1.1}
\begin{tabular*}{\linewidth}{@{\extracolsep{\fill}}lrr@{}}
\toprule
Order & PSNR (dB)\up & SSIM\up \\
\midrule
Chronological & 21.98 & 0.683 \\
Reverse & \bval{23.55} & \bval{0.702} \\
\bottomrule
\end{tabular*}
\end{table}

\subsection{Ablation Studies}\label{sec:ablation}

We first examine the two core components, global scene growth and multi-stage feed-forward
refinement, followed by refinement depth, training supervision, and clip processing order. The
gradient-input ablation is provided in \RefTab{fidfull}.

\paragraph{Core Components.} \RefTab{core} compares four configurations of global scene growth and
multi-stage feed-forward refinement. Without refinement, the initial Gaussians are rendered
directly; enabling refinement applies six passes. Independent short-clip reconstructions achieve
higher PSNR and SSIM on their respective clips, but produce separate Gaussian fields rather than a
single scene spanning the sequence. Global growth maintains one persistent Gaussian scene across
clips, which the multi-stage refiner further corrects. The full-model result matches the 16~s
evaluation in \RefTab{waymo}. Since evaluation protocols differ across growth settings, the
reported quality differences do not isolate the effect of global growth alone.

\paragraph{Refinement Depth.} \RefTab{depth} reports mean PSNR over three Waymo test scenes (A--C).
Increasing $K$ from 2 to 4 and 6 improves PSNR from 26.33 to 26.64 and 26.81~dB, respectively, with
a smaller gain from the final two passes.

\paragraph{Training Supervision.} \RefTab{training} compares three supervision choices at $K = 1$,
averaged over the same three test scenes. Joint supervision achieves 25.85~dB, improving over
rendering-only supervision by 1.10~dB and Gaussian-only supervision by 0.08~dB. All variants retain
photometric-gradient conditioning.

\newpage

\paragraph{Clip Processing Order.} \RefTab{order} compares chronological and reverse clip
processing for global scene growth, without multi-stage feed-forward refinement. Reverse processing
improves PSNR by 1.57~dB and SSIM by 0.019, supporting the strategy of establishing scene geometry
from later, typically closer observations before incorporating earlier views.
\section{Conclusion}\label{sec:conclusion}

We presented \textbf{SceneGrow}, combining persistent Gaussian scene growth with six-pass
gradient-conditioned feed-forward refinement for long driving sequences. Gaussian teacher and
rendering supervision train the network offline to predict geometry and appearance corrections. At
inference, its frozen weights generalize across scenes. Waymo and zero-shot Argoverse 2 results
demonstrate improved reconstruction and cross-clip continuity. Current limitations include tracked
actor boxes, buffered reverse accumulation, and refinement cost that grows with pass count; future
work will explore box-free online reconstruction.
\clearpage
\linespread{1.022}\selectfont
\section*{LLM Usage Statement}\phantomsection\addcontentsline{toc}{section}{LLM Usage Statement}

We used OpenAI Codex during manuscript preparation to assist with drafting and revising prose,
reorganizing the experimental narrative, refining English expression, and checking terminology and
consistency across the abstract, main text, captions, tables, and appendix. This assistance
included substantive rewriting and restructuring of existing material, beyond grammar correction.
Codex also assisted with searching publicly available literature and conference guidance, and with
checking whether descriptions of baseline implementations, evaluation settings, and comparisons
agreed with the supplied manuscript and experimental records.

Codex assisted with writing and modifying scripts for plots, qualitative comparison panels, and
LaTeX tables. These tasks included arranging existing rendered images, selecting and displaying
detail crops, adjusting labels, fonts, colors, and legends, and checking numerical agreement and
best-value highlighting. The qualitative panels were assembled from existing experimental images;
the assistance concerned their presentation and associated code. Codex was also used to inspect
compilation output, diagnose formatting issues, and check consistency between source files and
compiled PDFs.

The authors directed the revisions and reviewed the resulting text and figures. LLM suggestions are
not treated as scientific evidence: claims, citations, numerical results, and visual comparisons
remain subject to verification against the underlying sources and experimental records. The authors
retain responsibility for the scientific interpretation, accuracy, reproducibility, and final
content of the submission.
{\small
\phantomsection}
\clearpage
\nobalance
\appendix
\linespread{1.033}\selectfont
\setcounter{figure}{0}
\setcounter{table}{0}
\renewcommand{\thefigure}{S\arabic{figure}}
\renewcommand{\thetable}{S\arabic{table}}
\renewcommand{\theHfigure}{supp.\arabic{figure}}
\renewcommand{\theHtable}{supp.\arabic{table}}
\twocolumn[{
  \centering
  {\Large\bfseries Supplementary Material\par}
  \vspace{5pt}
  {\large\bfseries \sectiontitle\par}
  \vspace{11pt}
}]
\section{Per-Stage Trust-Region Residual Bounds}\label{app:bounds}

\begin{table}[t]
\centering
\caption{\textbf{Per-pass update scales} for static and dynamic Gaussian attributes.}\label{tab:scales}
\footnotesize
\setlength{\tabcolsep}{3pt}
\renewcommand{\arraystretch}{1.1}
\begin{tabular*}{\linewidth}{@{\extracolsep{\fill}}lcc@{}}
\toprule
Parameter group & Static ($\mathcal W$) & Dynamic ($\mathcal C_m$) \\
\midrule
Center $\bm\mu$ (m) & 0.02 & 0.30 \\
Log-scale $\ell$ & 0.25 & 0.70 \\
Rotation scale $b_q$ & 0.087 & 0.349 \\
Opacity (logit) & 0.50 & 2.00 \\
Appearance feature $\mathbf f$ & 0.50 & 1.00 \\
\bottomrule
\end{tabular*}
\end{table}

In Stage 3 (\RefSec{refiner} and Eq.~\eqref{eq:bounds}), the residual head predicts normalized
corrections $\mathbf r_\theta$ scaled by $\mathbf b\odot\tanh(\mathbf r_\theta)$. \RefTab{scales}
lists the update scales for static world Gaussians ($\mathcal W$) and canonical dynamic Gaussians
($\mathcal C_m$). Dynamic scales are wider to accommodate larger pose and motion uncertainty.
Position, log-scale, opacity-logit, and feature corrections are bounded component-wise by their
corresponding scales. Rotation instead uses the normalized relative quaternion
$[1,(b_q/2)\tanh(r_q)]$; $b_q$ is a rotation update scale, not a strict angular cap. Its induced
angle is at most $2\arctan(\sqrt{3}b_q/2)$.

\section{Long-Horizon Evaluation with Global Stacking}\label{app:stacking}

\begin{table*}[t]
\centering
\caption{\textbf{Global versus per-clip reconstruction} with SceneGrow ($K=6$) on eleven Waymo logs.
Bold compares matched-target quality and Gaussian counts within each row; protocols differ in context coverage.}\label{tab:global}
\footnotesize
\setlength{\tabcolsep}{1.5pt}
\renewcommand{\arraystretch}{1.07}
\begin{tabular*}{\linewidth}{@{\extracolsep{\fill}}l*{10}{c}@{}}
\toprule
& \multicolumn{3}{c}{Global (matched)} & \multicolumn{3}{c}{Per-clip (matched)}
& & Global (all) & \multicolumn{2}{c}{Gaussians (M)} \\
\cmidrule(lr){2-4}\cmidrule(lr){5-7}\cmidrule(lr){9-9}\cmidrule(lr){10-11}
Scene & PSNR\up & SSIM\up & LPIPS\dn & PSNR\up & SSIM\up & LPIPS\dn &
\shortstack{$\Delta$PSNR\\(dB)} & PSNR\up & Global & Per-clip \\
\midrule
A & 26.09 & 0.804 & 0.261 & \bval{28.73} & \bval{0.872} & \bval{0.185} & $-2.64$ & 25.81 & 9.54 & \bval{1.44} \\
B & 23.69 & 0.751 & 0.297 & \bval{25.51} & \bval{0.802} & \bval{0.253} & $-1.82$ & 24.21 & 10.76 & \bval{1.44} \\
C & 24.46 & 0.774 & 0.270 & \bval{26.58} & \bval{0.838} & \bval{0.203} & $-2.12$ & 24.62 & 9.42 & \bval{1.44} \\
D & 25.33 & 0.637 & 0.392 & \bval{27.12} & \bval{0.684} & \bval{0.349} & $-1.79$ & 25.82 & 10.49 & \bval{1.37} \\
E & 23.78 & 0.685 & 0.319 & \bval{26.19} & \bval{0.775} & \bval{0.237} & $-2.41$ & 24.03 & 11.04 & \bval{1.39} \\
F & 23.87 & 0.763 & 0.258 & \bval{26.24} & \bval{0.826} & \bval{0.187} & $-2.37$ & 23.90 & 7.75 & \bval{1.44} \\
G & 23.66 & 0.689 & 0.310 & \bval{25.26} & \bval{0.756} & \bval{0.246} & $-1.60$ & 23.81 & 11.07 & \bval{1.44} \\
H & 24.57 & 0.735 & 0.275 & \bval{26.70} & \bval{0.798} & \bval{0.228} & $-2.12$ & 24.68 & 9.60 & \bval{1.44} \\
I & 23.38 & 0.727 & 0.321 & \bval{24.74} & \bval{0.779} & \bval{0.261} & $-1.36$ & 23.87 & 10.87 & \bval{1.38} \\
J & 22.89 & 0.690 & 0.340 & \bval{25.15} & \bval{0.784} & \bval{0.246} & $-2.26$ & 22.95 & 11.26 & \bval{1.41} \\
K & 21.43 & 0.662 & 0.321 & \bval{23.39} & \bval{0.753} & \bval{0.239} & $-1.96$ & 21.85 & 11.36 & \bval{1.44} \\
\midrule
Mean (11 logs) & 23.92 & 0.720 & 0.306 & \bval{25.96} & \bval{0.788} & \bval{0.239} & $-2.04$ & 24.14 & 10.29 & \bval{1.42} \\
Mean (A--F) & 24.54 & 0.736 & 0.300 & \bval{26.73} & \bval{0.799} & \bval{0.236} & $-2.19$ & 24.73 & 9.83 & \bval{1.42} \\
\bottomrule
\end{tabular*}
\par\vspace{5pt}
\setlength{\tabcolsep}{3pt}
\renewcommand{\arraystretch}{1.1}
\begin{tabular*}{.70\linewidth}{@{\extracolsep{\fill}}lcc@{}}
\toprule
Recorded refinement cost & Global & Per-clip \\
\midrule
Time per window (s) & -- & 27.3 \\
Time per 16~s log (s)\dn & 477 & $\bm{\approx 218}$ \\
\bottomrule
\end{tabular*}
\end{table*}

This appendix reports the 16~s evaluation of SceneGrow ($K = 6$, \texttt{recur6}, Gaussian +
rendering supervision) in global mode on eleven Waymo validation logs, next to the per-clip result
of the same operator on the same logs. This diagnostic subset comprises six sequences used in the
main reconstruction comparisons and five additional validation sequences. Letter labels identify
examples consistently across tables and do not denote dataset scene IDs.

\paragraph{Protocols.} \emph{Global mode} builds one initial scene $G_0$ per log by stacking
20-frame windows in reverse order (voxel size 0.01~m, depth threshold 1.0~m, no joint
optimization), and runs the six-pass recurrent refinement once on that scene. Context is frames
$\{0,5,10,\ldots\}$ of the three front cameras. One render of the refined scene produces frames
0--159 for every camera, so each camera yields a single continuous 160-frame video without window
stitching. \emph{Per-clip mode} reconstructs eight independent 20-frame windows (starts
$0,20,\ldots,140$) with context frames $\{0,5,10,15\}$ of each window. Both modes use static-source
colour blend 0.75 and the same stage-1 base checkpoint. Global PNG frames and videos are kept on
the evaluation server and were not exported.

\paragraph{Frame coverage.} The $G_0$ used here was built from the full log (context frames up to
195, held-out frames up to 198), not from the first 160 frames. It therefore does not satisfy the
truncated-window rule of \RefSec{exp}, and its context set holds 40 frames rather than the 32 that
a 16~s window allows. To compare on equal targets, \RefTab{global} scores both modes on the 384
views that both modes hold out: frames 1--159 except multiples of 5, three cameras. The mean over
all global held-out views (frames 1--198, 471--477 views per log) is listed separately and is not
comparable to the per-clip column.

\paragraph{Results.} On the matched views, global stacking scores 23.92~dB, 0.720 SSIM and 0.306
LPIPS over the eleven logs, against 25.96~dB, 0.788 and 0.239 for per-clip reconstruction. Global
mode is lower on every log, by 1.36~dB on I up to 2.64~dB on A. Context density does not explain
the gap: on frames 0--159 both modes use the same 32 context timestamps, and global mode
additionally sees 8 later ones. Each per-clip window, however, is refined against its own four
context timestamps, while the global scene holds about 10~M Gaussians from the whole log and is
refined once against all 40 context frames, so detail that one window can fit is averaged over the
log. The global scene is consistent over time by construction: each camera is rendered as one
160-frame video from one scene, whereas per-clip videos change scene every 20 frames. This
experiment does not quantify that consistency. The seam metric of \RefTab{boundaryfull} would, but
it was not recomputed for these runs.

\paragraph{Cost.} Global mode spends 477~s on average in stage 2 per log, refinement over the full
scene. Per-clip mode spends 27.3~s per window, about 218~s for the eight windows of a 16~s log.
Both timings were measured on shared A100 GPUs under contention and are indicative only.

\section{Multi-Stage Design and Refinement Depth}\label{app:design}

Runtime measurements in Tables~\ref{tab:depthfull} and~\ref{tab:weight} were recorded on a shared
server and include contention. In \RefTab{weight}, recurrent $K = 1$ is unavailable because the
original grid used the independent single-step reference. Cascade stages 5--8 were each fine-tuned
for only five steps on scene A and do not form a matched training-budget comparison. The cascade
stores $2.43K$~M parameters, versus 2.43~M for shared recurrence.

\begin{figure}[t]
\centering
\includegraphics[width=\linewidth]{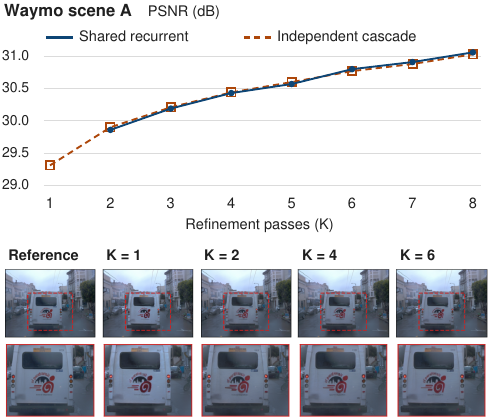}
\caption{\textbf{Shared recurrence versus independent cascades.} Top: PSNR across refinement depths.
Bottom: reconstructions at $K=1,2,4,6$ with enlarged details.}
\label{fig:passes}
\end{figure}
\begin{figure}[t]
\centering
\includegraphics[width=\linewidth]{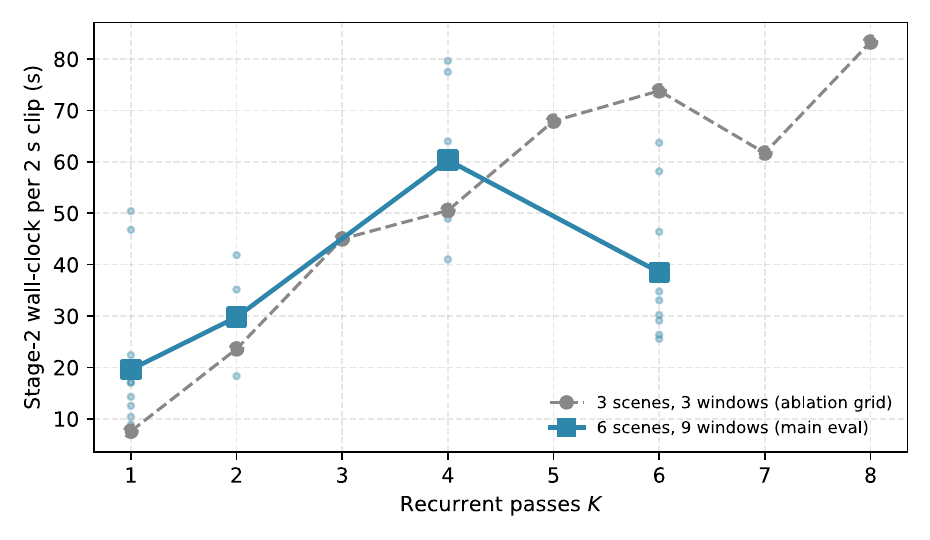}
\caption{\textbf{Refinement latency versus depth.} Circles: controlled three-scene measurements.
Squares: shared-server six-scene runs from \RefTab{depthfull}.}
\label{fig:latency}
\end{figure}

\paragraph{Independent Cascade and Shared Recurrence.} We compare two multi-stage designs: an
independent cascade uses separately trained operators $f_{\theta_1},\ldots,f_{\theta_K}$, whereas
shared recurrence repeatedly applies a single operator $f_\theta$ with a step embedding. The
evaluated four-stage cascade loads four distinct checkpoints; the selected six-pass recurrent model
applies the same checkpoint six times, recomputing rendering evidence and photometric gradients at
every pass. The recurrent operator and image decoder together contain approximately 2.43~M
parameters, independent of pass count. A cascade stores a separately trained operator and renderer
checkpoint for each stage.

\begin{figure*}[t]
\centering
\includegraphics[width=\linewidth]{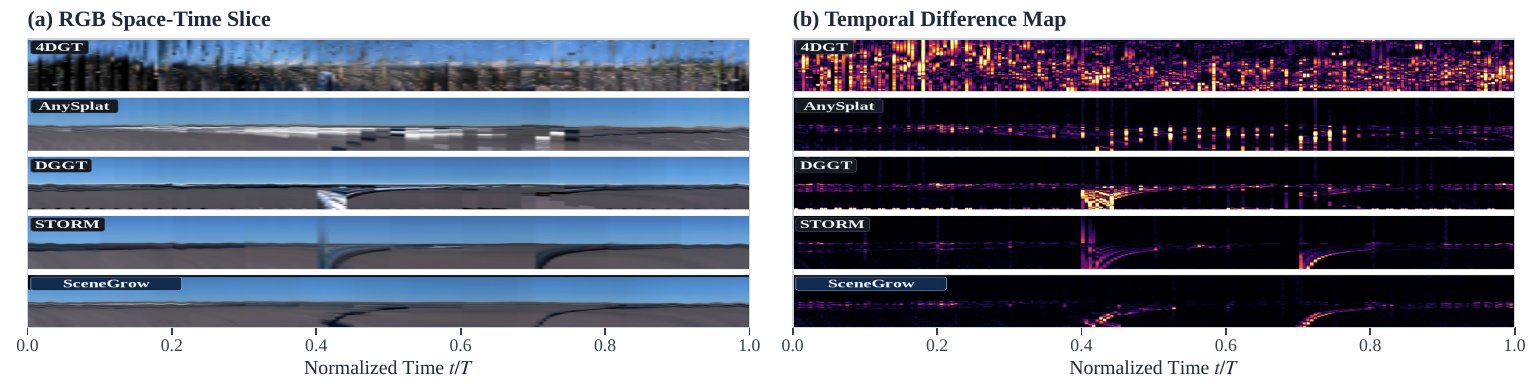}
\caption{\textbf{Space-time appearance on Waymo scene A.} (a) Vertical RGB strips concatenated over
time. (b) Adjacent-time RGB differences; brighter regions indicate larger changes.}
\label{fig:strips}
\end{figure*}

\paragraph{Comparison under the Three-Window Protocol.} \RefTab{weight} evaluates three
non-overlapping windows per scene, with 144 held-out images, on scenes A, B, and C. At four passes,
the independent cascade obtains 30.44/23.95/25.32~dB, while shared recurrence obtains
30.43/24.02/25.48~dB. The shared model thus closely matches the cascade on A and improves the other
two scenes while keeping parameter storage constant. Six shared passes reach 30.80/24.11/25.53~dB.
The corresponding three-scene means are 26.57~dB for \texttt{cascade4}, 26.64~dB for
\texttt{recur4}, and 26.81~dB for \texttt{recur6}.

\paragraph{Choice of Six Shared Passes.} Under the separate nine-window protocol, with 432 held-out
images per scene, \RefTab{depthfull} reports mean PSNR over six Waymo sequences: four shared passes
achieve 26.69~dB and six achieve 26.80~dB. We select \texttt{recur6} to retain this additional
reconstruction gain with fixed model parameters. Increasing depth to eight passes further improves
scene A to 31.06~dB under the three-window protocol, but incurs additional rendering and refinement
passes. Improvements are not strictly monotonic for every scene: scene C has a small decrease at $K
= 7$. These depth ablations are distinct from the independent-cascade versus shared-recurrence
design comparison.

\paragraph{Truncated Training Protocol.} The shared operator is initialized from a single-step
gradient-conditioned checkpoint. Training samples $k\in\{0,1,2,3\}$, applies $k$ current-weight
passes, and supervises the next prediction. Earlier passes retain photometric derivative
computation but truncate the outer training graph. The truncation depth is $K_t=4$. The eight-row
step-embedding table is zero-initialized; rows 0--3 are trained, while the later rows remain zero
in the evaluated checkpoint. The six-pass model uses step indices 0--5. Rendering-only removes
Gaussian supervision and Gaussian-only removes rendering supervision; neither change removes
photometric-gradient conditioning. Gaussian-only multi-stage results use the independent cascade.

\section{Baseline Evaluation Protocols}\label{app:protocols}

\paragraph{Baseline Protocols.} In main-paper \RefTab{waymo}, \flag{} marks unofficial PointForward
and UFO reproductions; UFO uses $160\times240$ images. $\dagger$SceneGrow uses $576\times768$
images and nine short-clip windows per sequence. DGGT uses three cameras at 2~s and per-camera
evaluation at longer horizons. \S{} denotes pose-free Sim(3) alignment; $\ddagger$ monocular
front-camera interpolation at $504\times504$; $\star$ released \texttt{pa-multiview} weights; and
\P{} LiDAR-initialized optimization. $\natural$STORM uses an unofficial checkpoint, while
Deformable-3DGS results are transcribed. These protocol differences limit direct comparisons.

\section{Additional Temporal-Consistency Analysis}\label{app:gradient}

\RefFig{strips} complements the main-paper gradient profiles with fixed vertical RGB strips
concatenated in temporal order and their adjacent-time differences. \RefTab{gradstats} summarizes
the profiles over the same sequence. SceneGrow ($K = 6$) has the lowest P95 and maximum, while
STORM has the lowest mean. Motion, occlusions, and spatial blur also affect these statistics, so
they should be interpreted together with RGB detail.

\section{Additional Novel-View and Boundary Evaluation}\label{app:additional}

\RefTab{fidfull} evaluates novel-view FID on Waymo scene A at 2 and 16~s, with common
$240\times160$ support and LANCZOS resampling. \RefTab{boundaryfull} compares seven seams over 160
frames: $\rho=\Delta_{\mathrm{bnd}}/\Delta_{\mathrm{int}}$ compensates for ground-truth
transitions, and band $\Delta\mathrm{PSNR}$ compares a $\pm2$-frame seam neighborhood against
interiors. Single-pass SceneGrow uses independent clips, whereas the six-pass configuration also
changes scene construction.

\section{Computational Cost of Refinement Variants}\label{app:cost}

\RefFig{cost} compares the fastest measured single-step SceneGrow configuration with external
methods in terms of quality and processing cost. These measurements characterize the residual-only
ablation, while the six-pass model's refinement cost is reported in \App{design}. The retained
SceneGrow ablation uses $576\times768$ inputs and averages 0.548~s/frame; its own quality and
scaling measurements are used consistently. Baselines retain native resolutions. Filled and hollow
markers indicate feed-forward and scene-optimization methods; optimization timings include fitting.
UFO timings use a separate run from main-paper \RefTab{waymo}, and Instant NuRec excludes model
loading and PLY export.

\onecolumn
\captionsetup{hypcap=false}
\noindent
\begin{minipage}{\linewidth}
\centering
\captionof{table}{\textbf{Refinement-depth evaluation} on six Waymo scenes over nine clips each. PSNR is in dB;
$t$ denotes shared-server runtime. Bold marks the best quality and lowest recorded time.}\label{tab:depthfull}
\small
\setlength{\tabcolsep}{1.5pt}
\renewcommand{\arraystretch}{1.32}
\begin{tabular*}{\linewidth}{@{\extracolsep{\fill}}lc*{9}{c}@{}}
\toprule
Configuration & $K$ & A & B & C & D & E & F & \shortstack{Mean\\PSNR\up} & \shortstack{Mean\\SSIM\up} & $t$ (s) \\
\midrule
SceneGrow ($K=1$) & 1 & 27.59 & 25.29 & 25.75 & 27.18 & 25.72 & 25.32 & 26.14 & 0.785 & \bval{19.6} \\
Independent cascade & 2 & 27.87 & 25.53 & 26.06 & 27.31 & 25.98 & 25.61 & 26.39 & 0.791 & 28.2 \\
\midrule
SceneGrow ($K=2$) & 2 & 27.90 & 25.56 & 26.08 & 27.19 & 26.00 & 25.71 & 26.41 & 0.791 & 29.8 \\
SceneGrow ($K=4$) & 4 & 28.25 & 25.83 & 26.43 & 27.35 & 26.24 & 26.03 & 26.69 & 0.798 & 60.3 \\
SceneGrow ($K=6$) & 6 & \bval{28.43} & \bval{25.92} & \bval{26.57} & \bval{27.39} & \bval{26.33} & \bval{26.18} & \bval{26.80} & \bval{0.801} & 38.5 \\
\bottomrule
\end{tabular*}
\end{minipage}
\par\vfill\noindent
\begin{minipage}{\linewidth}
\centering
\captionof{table}{\textbf{Depth and weight-sharing ablation} on three Waymo scenes.
Bold marks the best quality and lowest recorded time per scene. Extended-cascade
training and timing limitations are discussed in the text.}\label{tab:weight}
\small
\setlength{\tabcolsep}{2pt}
\renewcommand{\arraystretch}{1.35}
\begin{tabular*}{\linewidth}{@{\extracolsep{\fill}}lc*{6}{c}@{}}
\toprule
 & & \multicolumn{3}{c}{Independent cascade} & \multicolumn{3}{c}{SceneGrow (shared, $K$ passes)} \\
\cmidrule(lr){3-5}\cmidrule(lr){6-8}
Scene & $K$ & PSNR\up & SSIM\up & $t$ (s) & PSNR\up & SSIM\up & $t$ (s) \\
\midrule
\multirow{8}{*}{A} & 1 & 29.31 & 0.887 & \bval{8.3} & -- & -- & -- \\
 & 2 & 29.90 & 0.895 & 12.9 & 29.86 & 0.895 & 13.2 \\
 & 3 & 30.21 & 0.901 & 17.4 & 30.19 & 0.901 & 22.1 \\
 & 4 & 30.44 & 0.905 & 22.2 & 30.43 & 0.906 & 84.9 \\
 & 5 & 30.60 & 0.908 & 26.7 & 30.57 & 0.909 & 62.8 \\
 & 6 & 30.77 & 0.910 & 31.2 & 30.80 & 0.912 & 62.1 \\
 & 7 & 30.88 & 0.912 & 39.5 & 30.91 & 0.913 & 96.7 \\
 & 8 & 31.03 & 0.914 & 56.1 & \bval{31.06} & \bval{0.915} & 120.3 \\
\midrule
\multirow{8}{*}{B} & 1 & 23.49 & 0.782 & \bval{7.4} & -- & -- & -- \\
 & 2 & 23.78 & 0.785 & 21.2 & 23.87 & 0.785 & 36.0 \\
 & 3 & 23.89 & 0.787 & 23.8 & 23.96 & 0.787 & 81.9 \\
 & 4 & 23.95 & 0.788 & 22.4 & 24.02 & 0.788 & 37.1 \\
 & 5 & 24.05 & 0.789 & 21.5 & 24.04 & 0.789 & 108.7 \\
 & 6 & 24.12 & 0.790 & 25.0 & 24.11 & 0.790 & 121.0 \\
 & 7 & 24.17 & 0.791 & 28.6 & 24.12 & 0.790 & 47.1 \\
 & 8 & \bval{24.23} & \bval{0.792} & 43.3 & 24.16 & 0.790 & 83.1 \\
\midrule
\multirow{8}{*}{C} & 1 & 24.76 & 0.788 & 84.5 & -- & -- & -- \\
 & 2 & 25.17 & 0.796 & 109.8 & 25.27 & 0.797 & 21.6 \\
 & 3 & 25.28 & 0.800 & 28.6 & 25.39 & 0.801 & 31.0 \\
 & 4 & 25.32 & 0.802 & \bval{19.9} & 25.48 & 0.804 & 29.6 \\
 & 5 & 25.42 & 0.804 & 23.6 & 25.50 & 0.805 & 32.3 \\
 & 6 & 25.46 & 0.806 & 27.5 & 25.53 & 0.807 & 38.3 \\
 & 7 & 25.52 & 0.807 & 31.5 & 25.50 & 0.807 & 41.4 \\
 & 8 & \bval{25.54} & \bval{0.808} & 35.5 & \bval{25.54} & \bval{0.808} & 46.5 \\
\midrule
Parameters (M) & & \multicolumn{3}{c}{$2.43\,K$} & \multicolumn{3}{c}{2.43} \\
\bottomrule
\end{tabular*}
\end{minipage}
\par\clearpage

\noindent
\begin{minipage}{\linewidth}
\centering
\includegraphics[width=\linewidth]{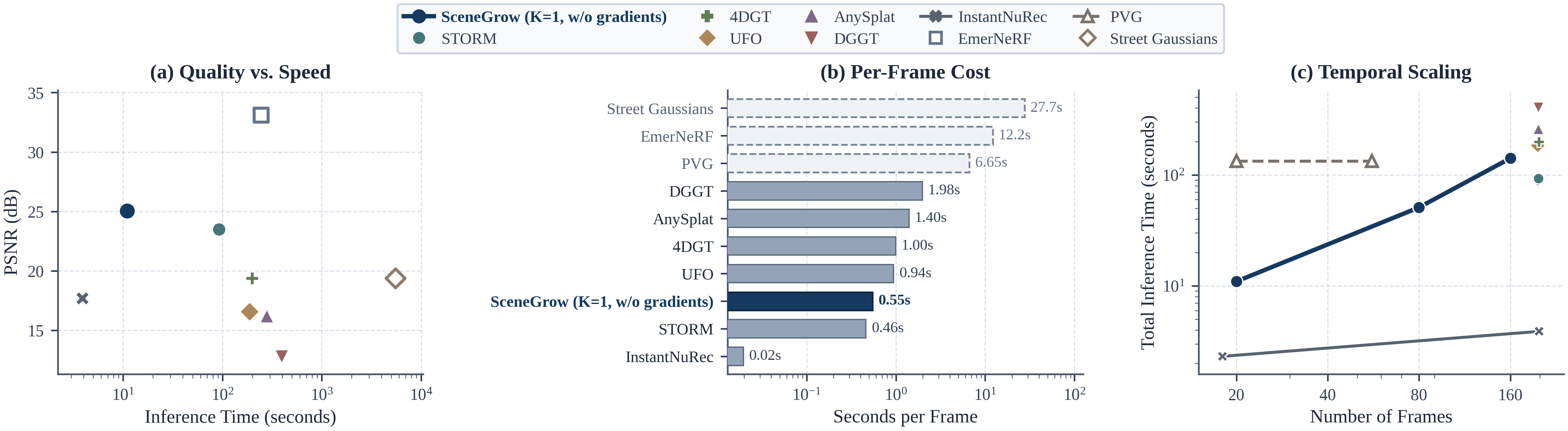}
\captionof{figure}{\textbf{Quality and processing cost.} (a) Quality--time trade-off. (b) Per-frame cost.
(c) Temporal scaling. SceneGrow denotes the fastest measured single-pass, residual-only ablation;
protocols differ across methods.}
\label{fig:cost}
\end{minipage}
\par\vfill\noindent
\begin{minipage}{\linewidth}
\centering
\captionof{table}{\textbf{Temporal-gradient statistics} for main-paper \RefFig{temporal}.
Bold and underline mark the lowest and second-lowest values.}\label{tab:gradstats}
\small
\setlength{\tabcolsep}{3pt}
\renewcommand{\arraystretch}{1.1}
\begin{tabular*}{1.0\linewidth}{@{\extracolsep{\fill}}lrrr@{}}
\toprule
Method & Mean\dn & P95\dn & Max\dn \\
\midrule
4DGT & 0.01104 & 0.02003 & 0.02842 \\
AnySplat & 0.00297 & 0.00977 & 0.02083 \\
DGGT & 0.00274 & 0.01029 & 0.03159 \\
STORM & \bval{0.00131} & \underline{0.00424} & \underline{0.01213} \\
SceneGrow ($K=6$) & \underline{0.00138} & \bval{0.00343} & \bval{0.00509} \\
\bottomrule
\end{tabular*}
\end{minipage}
\par\vfill\noindent
\begin{minipage}{\linewidth}
\centering
\captionof{table}{\textbf{Novel-view FID} on Waymo scene A at a common $240\times160$ resolution.
Lower is better; bold marks the best values. \flag Unofficial reproduction.}\label{tab:fidfull}
\small
\setlength{\tabcolsep}{3pt}
\renewcommand{\arraystretch}{1.1}
\begin{tabular*}{1.0\linewidth}{@{\extracolsep{\fill}}lrr@{}}
\toprule
Method & 2~s FID\dn & 16~s FID\dn \\
\midrule
PointForward\flag~\cite{r9} & 24.92 & 75.39 \\
UFO\flag~\cite{r22} & 127.33 & 120.02 \\
DGGT~\cite{r3} & 277.39 & 207.11 \\
AnySplat~\cite{r14} & 166.95 & 163.45 \\
4DGT~\cite{r30} & 197.22 & 187.53 \\
Instant NuRec~\cite{r12} & 391.61 & 315.47 \\
Street Gaussians~\cite{r31} & 159.44 & 262.44 \\
STORM~\cite{r33} & 58.69 & 311.19 \\
PVG~\cite{r4} & 64.26 & 95.46 \\
\midrule
SceneGrow ($K=1$, w/o gradients) & 29.59 & 67.55 \\
SceneGrow ($K=1$) & 25.43 & 52.15 \\
SceneGrow ($K=6$) & \bval{21.28} & \bval{48.46} \\
\bottomrule
\end{tabular*}
\end{minipage}
\par\vfill\noindent
\begin{minipage}{\linewidth}
\centering
\captionof{table}{\textbf{Cross-clip continuity} on Waymo scene A across seven seams.
Bold marks the best values within each resolution group. \flag Unofficial reproduction.}\label{tab:boundaryfull}
\small
\setlength{\tabcolsep}{2pt}
\renewcommand{\arraystretch}{1.1}
\begin{tabular*}{1.0\linewidth}{@{\extracolsep{\fill}}lcrr@{}}
\toprule
Method & $H\times W$ & $\rho$ \dn & \shortstack{$\Delta$PSNR\up\\(dB)} \\
\midrule
PointForward\flag~\cite{r9} & $576\times768$ & \bval{3.39} & $\bm{-0.71}$ \\
SceneGrow ($K=1$) & $576\times768$ & 4.93 & $-0.81$ \\
\midrule
PointForward\flag~\cite{r9} & $160\times240$ & 9.13 & $-0.78$ \\
SceneGrow ($K=1$) & $160\times240$ & 13.65 & $-0.99$ \\
DGGT~\cite{r3} & $160\times240$ & 8.64 & $-0.04$ \\
SceneGrow ($K=6$) & $160\times240$ & \bval{1.02} & $\bm{+0.10}$ \\
\bottomrule
\end{tabular*}
\end{minipage}
\par
\end{document}